\documentclass[conference]{IEEEtran}
\IEEEoverridecommandlockouts
\usepackage{amsmath,amssymb,amsfonts}
\usepackage{graphicx}
\usepackage{textcomp}
\usepackage{xcolor}
\usepackage{bm}
\usepackage{amsmath}
\usepackage{amssymb}
\usepackage{amsthm}
\usepackage{mathrsfs}
\usepackage{enumerate}
\usepackage{multirow}
\usepackage{color}
\usepackage{threeparttable}
\usepackage{subfigure}

\usepackage[square, comma, sort&compress, numbers]{natbib}
\usepackage[pagebackref=false,breaklinks=true,colorlinks,bookmarks=false,hypertexnames=false]{hyperref}  
\usepackage{times}
\usepackage{array}
\usepackage{verbatim}
\usepackage{bbding}
\usepackage{algorithm}
\usepackage{algorithmicx}
\usepackage{algpseudocode}

\usepackage{lettrine}
\usepackage{pifont}

\newcommand{\xmark}{{\color{gray}\ding{55}}}

\def\BibTeX{{\rm B\kern-.05em{\sc i\kern-.025em b}\kern-.08em
    T\kern-.1667em\lower.7ex\hbox{E}\kern-.125emX}}
    
\begin{document}

\title{PHIDet: Profile-Guided Head Intervention for Few-Shot Remote Sensing Object Detection}


\author{
\IEEEauthorblockN{
Yimeng Tao\textsuperscript{1},
Yan Ding\textsuperscript{1},
Bo Mo\textsuperscript{1},
Dawei Li\textsuperscript{2}
}
\IEEEauthorblockA{
\textsuperscript{1}\textit{School of Aerospace Engineering, Beijing Institute of Technology}\\
Beijing, China\\
\{yimeng, dingyan, mobo\}@bit.edu.cn
}
\IEEEauthorblockA{
\textsuperscript{2}\textit{Southwest Institute of Technical Physics}\\
Chengdu, China\\
925521373@qq.com
}
}

\maketitle

\begin{abstract}
Few-shot remote sensing object detection requires a pretrained detector to use visual cues that may remain latent under limited supervision.
In GroundingDINO, masking a single attention head can either improve or degrade detection, raising the question of how to use this variation during adaptation.
We propose PHIDet, which uses the change in detection accuracy after masking each head to guide both fine-tuning and inference.
Interventional Head Profiling (IHP) measures the signed change in mean average precision (mAP) for each of 240 heads on a validation set.
Profile-Guided Stochastic Regularization (PGSR) masks heads less often when their removal hurts detection and more often when it improves detection.
Profile-Guided Deterministic Masking (PGDM) reuses the same scores at inference to suppress heads whose removal improved mAP beyond a fixed threshold.
On the held-out test sets, PHIDet improves over the GroundingDINO baseline by 3.4 to 4.8 mAP points on DIOR and 3.5 to 8.1 points on NWPU-VHR-10 across the evaluated shot settings.
\end{abstract}


\section{Introduction}

Remote sensing detectors must localize objects that vary widely in scale and often occupy only a few pixels amid clutter~\cite{li2020object,cheng2014multi}. A small aircraft, for example, may be recognizable from its outline at one resolution but only from the surrounding runway at another. Collecting enough bounding boxes to cover such variation is expensive. Few-shot detection therefore seeks to adapt a detector with only a few labeled examples per category. GroundingDINO~\cite{liu2024grounding} and LAE-DINO~\cite{pan2025locate} offer pretrained detectors for this purpose, while RemoteCLIP~\cite{liu2024remoteclip} provides aligned image and text representations for remote sensing.

Few-shot detectors use support features to represent categories~\cite{yan2019meta,fan2020few,han2023few} or restrict how the detector updates its parameters during fine-tuning~\cite{wang2020frustratingly,sun2021fsce,qiao2021defrcn}. In remote sensing, prototype refinement and specialized classification and regression objectives help distinguish visually similar categories~\cite{cheng2021prototype,lu2023breaking,liu2024sae}. More recent methods adapt detectors that recognize new categories~\cite{zhou2022detecting,zhang2023detect,fu2024cross} by searching over augmentations or generating additional training images~\cite{pan2025enhance,li2025domainrag}. These approaches leave open a question about the detector itself. Which attention heads help the detector use the visual evidence already available to it, and which interfere with its predictions on the target task?

The distinction between what a model has learned and what it uses under specific task conditions motivates the study of latent knowledge~\cite{shen2026latentknowledge}. For detection, a useful first test is to hold the input and model weights fixed and vary which internal signals reach the prediction layers. Prior studies show that attention heads differ in their roles and sensitivity to removal~\cite{michel2019sixteen,voita2019analyzing}. We therefore mask each of 240 heads in the feature enhancer and decoder of GroundingDINO in turn and measure the change in mAP on the same images.

\begin{figure*}[!t]
    \centering
    \includegraphics[width=0.98\textwidth]
    {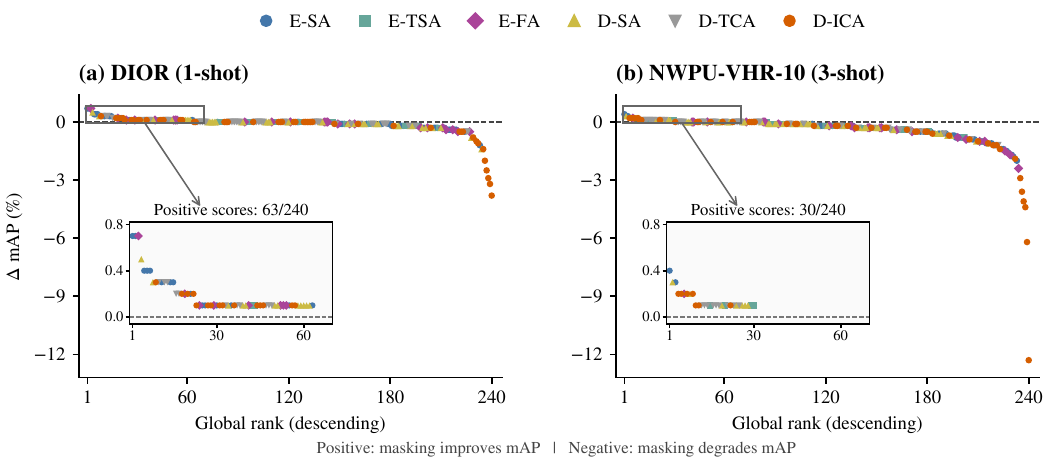}
    \caption{Effect of masking one attention head at a time on (a) DIOR with one shot and (b) NWPU-VHR-10 with three shots. Each panel ranks 240 heads across six attention types by masked minus unmasked mAP on the validation set. Positive values indicate improvements. Insets enlarge the positive scores, which include changes below the inference threshold.}
    \label{fig:head_heterogeneity}
\end{figure*}

In Fig.~\ref{fig:head_heterogeneity}, masking a single head improves mAP for 63 of 240 heads on DIOR with one shot and 30 of 240 on NWPU-VHR-10 with three shots. Removing other heads sharply reduces mAP. The sign of this change tells us whether a head helps or hinders detection at the checkpoint under evaluation. It does not establish that an individual head stores a particular visual concept.

The challenge is to use these measurements after the detector changes. A head that appears harmful in isolation may become useful as other heads adapt, and masking several heads can have a different effect from masking each one separately. We therefore use the scores to modulate how often each head participates in training and test whether the same scores remain useful for selecting a fixed mask at inference.

We propose \textbf{PHIDet} for few-shot adaptation of GroundingDINO~\cite{liu2024grounding}. Interventional Head Profiling (IHP) measures the change in mAP when each head is masked after an initial period of fine-tuning. Profile-Guided Stochastic Regularization (PGSR) uses two thresholds to assign three masking probabilities during the remaining epochs. Profile-Guided Deterministic Masking (PGDM) reuses the upper threshold at inference, so a small positive change alone does not trigger suppression. Profiling requires a labeled validation set and additional forward evaluations. The training loss and total number of epochs remain unchanged.

Our contributions are as follows.
\begin{itemize}
    \item We measure how masking each of 240 heads across six attention types changes detection accuracy. The sign distinguishes heads whose removal helps detection from those whose removal hurts it.
    \item We use one profile to set masking probabilities during adaptation and to select a fixed inference mask. This links the two stages without a second round of profiling at deployment.
    \item We evaluate PHIDet on DIOR and NWPU-VHR-10. On DIOR, comparisons at matched masking budgets isolate the value of assigning probabilities by head, and a separate ablation measures the gain from reusing the profile at inference.
\end{itemize}

\section{Related Work}

\subsection{Few-Shot Object Detection in Natural and Remote Sensing Imagery}
When labeled images are scarce, augmentation and global context can improve region features, as in the VIPriors detection challenge~\cite{shen2021vipriors}. Few-shot object detection additionally requires adapting to categories with only a few support examples. Meta R-CNN~\cite{yan2019meta}, Attention-RPN~\cite{fan2020few}, and variational feature aggregation~\cite{han2023few} use support features to condition detection. TFA~\cite{wang2020frustratingly}, FSCE~\cite{sun2021fsce}, and DeFRCN~\cite{qiao2021defrcn} adapt a pretrained detector through selective fine-tuning, contrastive proposal encoding, or decoupled optimization. Cross-domain benchmarks~\cite{xiong2023cdfsod} test these strategies when the appearance of target objects differs from that of the training data.

Remote sensing adds the difficulty of retaining spatial detail across scales. LR-FPN~\cite{li2024lrfpn} incorporates positional cues from shallow features, while Fourier-FPN~\cite{tang2024fourierfpn} combines Fourier and convolutional features to detect tiny oriented objects. Liu et al.~\cite{liu2024fpfgannet} first select relevant regions and then apply attention at the pixel level within them. With few annotations, other methods aggregate features across scales~\cite{gao2024fsod4rsi}, contrast object representations~\cite{chen2022multiscale}, balance attention between base and novel categories~\cite{zhu2024balancing}, or generate diverse regional features~\cite{zhang2024diverse}.
Prototype-CNN~\cite{cheng2021prototype} uses class prototypes for detection, and ICPE~\cite{lu2023breaking} refines prototypes through interactions between support and query information. SAE-FSDet~\cite{liu2024sae} addresses classification and localization with a label-consistent classifier and gradual regression. These methods improve how the detector represents an object or category. They leave open how to select individual attention heads for intervention using a common detection metric.

\subsection{Adaptation of Foundation Models and Attention Head Intervention}
DETR~\cite{carion2020detr} and Deformable DETR~\cite{zhu2020deformable} use object queries to aggregate visual evidence for detection.
ViLD~\cite{gu2022vild}, F-VLM~\cite{kuo2023fvlm}, and Detic~\cite{zhou2022detecting} extend the recognition vocabulary through distillation, frozen visual encoders, or image labels. GLIP~\cite{li2022glip}, OWL-ViT~\cite{minderer2022owlvit}, OWLv2~\cite{minderer2023owlv2}, YOLO-World~\cite{cheng2024yoloworld}, and GroundingDINO~\cite{liu2024grounding} support localization from text queries. DE-ViT~\cite{zhang2023detect} and CD-ViTO~\cite{fu2024cross} adapt detection to new classes with visual examples. SkyScript~\cite{wang2024skyscript}, GeoRSCLIP~\cite{zhang2024georsclip}, RemoteCLIP~\cite{liu2024remoteclip}, and LAE-DINO~\cite{pan2025locate} bring language supervision to remote sensing. ETS~\cite{pan2025enhance} searches over adaptation choices, whereas Domain-RAG~\cite{li2025domainrag} generates training images using retrieved examples.

Studies of latent knowledge distinguish evidence that a representation contains useful information from evidence that a model uses it~\cite{shen2026latentknowledge}. DNA~\cite{dou2026dna} identifies units sensitive to image forgery, and DiffNeuron~\cite{gao2026diffneuron} compares activation differences on targets and backgrounds to select neurons for anomaly and change detection. At the level of attention heads, ablation studies reveal variation in functional importance~\cite{michel2019sixteen,voita2019analyzing}. Related work uses importance scores for pruning~\cite{molchanov2019importance,palenzuela2025importance} and attention maps for segmentation~\cite{hanna2025know}. Our intervention measures the effect of a head on the detector's output by changing that head's contribution while keeping the checkpoint fixed.

Stochastic regularization provides another perspective
for exploiting structural redundancy in deep neural
networks. Stochastic Depth~\cite{huang2016deep} and
LayerDrop~\cite{fan2019reducing} randomly bypass
network layers during training, while Targeted
Dropout~\cite{gomez2019learning} selectively applies
stochastic perturbations to weights or units to improve
robustness to subsequent pruning.
At the attention level, Scheduled
DropHead~\cite{zhou2020scheduled} randomly masks
entire attention heads and adjusts the masking rate
throughout training to mitigate head domination and
overfitting. DropKey~\cite{li2023dropkey} further
introduces stochastic masking into the attention
computation of vision Transformers.
For few-shot detection, the direction of a change matters. A large drop in mAP after masking a head favors retaining it, whereas a large increase makes it a candidate for suppression. PHIDet uses this distinction to assign masking probabilities during fine-tuning and tests whether the same ranking remains informative after adaptation.

\section{Proposed Method}\label{sec:method}

\subsection{Overview}\label{sec:overview}

\begin{figure*}[t]
\centering
\includegraphics[width=\linewidth]{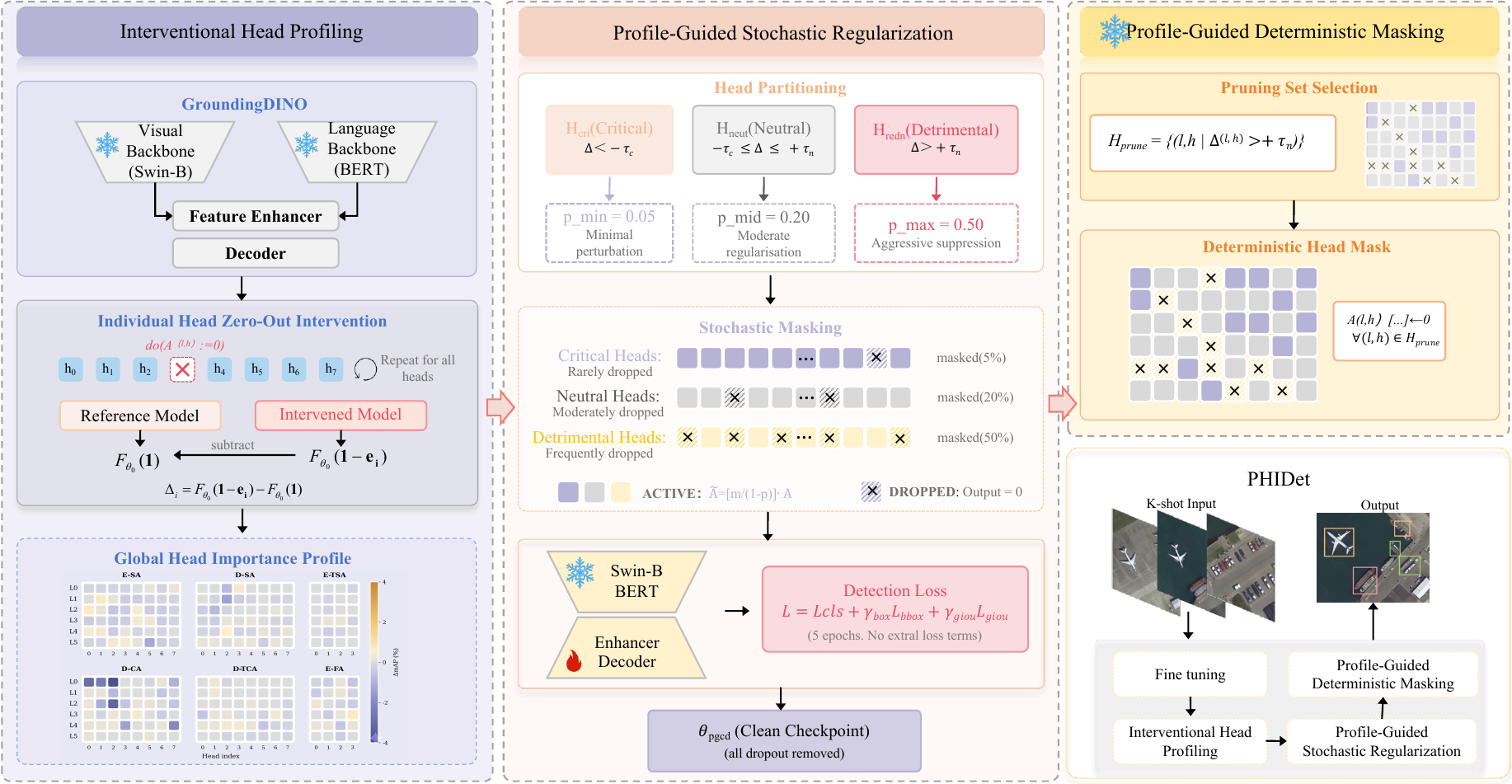}
\caption{PHIDet uses one profile for training and inference. IHP measures the effect of masking each of 240 heads at the reference checkpoint. PGSR assigns three masking probabilities for the remaining training epochs. PGDM suppresses heads above the upper threshold at inference. The head patterns are schematic.}
\label{fig:pipeline}
\end{figure*}

Fig.~\ref{fig:pipeline} and Algorithm~\ref{alg:full} show how PHIDet adapts GroundingDINO. We first fine-tune the detector on the support set for 15 epochs to obtain the reference checkpoint $\theta_0$. IHP then measures the effect of masking each head at $\theta_0$ on the validation set $\mathcal{D}_{\mathrm{val}}$. PGSR uses these scores during the final five epochs, and PGDM uses the same scores at inference. The profile is specific to the dataset and shot setting.

\subsection{IHP}\label{sec:pathbank}

\subsubsection{Head-Level Zero-Out Intervention}\label{sec:zeroout}\label{sec:scope}
We profile six attention types in the feature enhancer
and decoder of GroundingDINO~\cite{liu2024grounding},
covering intramodal feature enhancement, vision-language
fusion, and object query decoding
(Table~\ref{tab:attn_scope}).
Let $\mathcal{T}$ denote the set of attention types and $[N]\triangleq\{0,1,\ldots,N-1\}$.
For each type $t$, $L_t$ and $H_t$ denote the number of layers and heads per layer, respectively.
Its head set is $\mathcal{H}_t=\{(t,l,h)\mid l\in[L_t],\ h\in[H_t]\}$.
The complete profiling space is
\begin{equation}
\mathcal{H}=\bigcup_{t\in\mathcal{T}}\mathcal{H}_t,
\qquad |\mathcal{H}|=\sum_{t\in\mathcal{T}} L_tH_t=240.
\label{eq:head_space}
\end{equation}
We index each head by $i=(t,l,h)\in\mathcal{H}$.

Inspired by importance-based pruning and head-level
ablation studies~
\cite{molchanov2019importance,michel2019sixteen,voita2019analyzing}, we intervene on one attention head at a time by zeroing its corresponding channel slice immediately before the output projection.
Let $\mathbf{A}^{(t,l,h)}$ denote the pre-projection output of head $h$ in layer $l$ of attention type $t$.
For bidirectional fusion attention, $\mathbf{A}^{(t,l,h)}$ comprises the corresponding head outputs in both the visual and textual branches, which are zeroed out simultaneously as a single intervention.
We express the original module output as
\begin{equation}
\mathbf{O}^{(t,l)}=\Phi_{t,l}\left(
\{\mathbf{A}^{(t,l,h)}\}_{h\in[H_t]};\mathbf{R}^{(t,l)}\right),
\label{eq:mha_forward}
\end{equation}
where $\Phi_{t,l}$ denotes the module-specific output operations, including head aggregation and output projection, and $\mathbf{R}^{(t,l)}$ denotes the residual inputs, if any.

For a selected head $i$, define $z_j^{(i)}=0$ if $j=i$ and $z_j^{(i)}=1$ otherwise.
The intervention is
\begin{equation}
\widetilde{\mathbf{A}}_j=z_j^{(i)}\mathbf{A}_j,
\qquad j\in\mathcal{H}.
\label{eq:head_zeroout}
\end{equation}
For a fusion head, the same scalar mask is applied to both branch outputs.
The masked head outputs are propagated through the corresponding output projections and the subsequent detector computations.
After each evaluation, we restore the selected head.
The reference checkpoint, validation set, and evaluation configuration remain fixed throughout profiling.

\subsubsection{Global Head Importance Profiling}

Let $\mathcal{M}_{\theta,\mathbf{z}}$ denote the detector with parameters $\theta$ and binary head gate vector $\mathbf{z}\in\{0,1\}^{|\mathcal{H}|}$.
On the fixed validation set $\mathcal{D}_{\mathrm{val}}$, define $F_\theta(\mathbf{z})=\mathrm{mAP}(\mathcal{M}_{\theta,\mathbf{z}};\mathcal{D}_{\mathrm{val}})$.
We express $F_\theta$ on a scale from 0 to 100. For the reference checkpoint $\theta_0$, the effect of masking head $i$, in mAP points, is
\begin{equation}
\Delta_i\triangleq F_{\theta_0}(\mathbf{1}-\mathbf{e}_i)
                    -F_{\theta_0}(\mathbf{1}),
\label{eq:delta_map}
\end{equation}
where $\mathbf{e}_i$ is the unit vector corresponding to head $i$.
A negative $\Delta_i$ means that removing head $i$ lowers mAP, while a positive $\Delta_i$ means that removing it improves mAP. Each score measures a marginal effect with all other heads active. The sum of several scores need not predict the effect of jointly masking those heads.
We assemble all 240 raw signed scores into a single profile
\begin{equation}
\mathcal{P}:\mathcal{H}\rightarrow\mathbb{R},\quad i\mapsto\Delta_i,
\label{eq:pathbank}
\end{equation}
and sort the heads across all six types in descending order of the change upon masking,
\begin{equation}
\begin{aligned}
\pi&=\operatorname{argsort}_{i\in\mathcal{H}}^{\downarrow}(\Delta_i),\\
\Delta_{\pi_1}&\geq\cdots\geq\Delta_{\pi_{|\mathcal{H}|}}.
\end{aligned}
\label{eq:global_rank}
\end{equation}
We retain the identity of each head and resolve ties using a fixed head order. Each profile costs 241 evaluations on $\mathcal{D}_{\mathrm{val}}$, one with all heads active and 240 with a single head masked. The ordering supports the progressive masking analysis, while the two intervention rules use the raw scores.

\subsection{PGSR}\label{sec:fsspd}

\subsubsection{Masking Probability Assignment}
PGSR uses $\mathcal{P}$ to assign nonuniform head masking probabilities during fine-tuning.
We partition $\mathcal{H}$ into critical, neutral, and detrimental tiers using shared nonnegative thresholds $\tau_c$ and $\tau_n$:
\begin{equation}
\begin{aligned}
\mathcal{H}_{\mathrm{crit}}&=\{i\in\mathcal{H}:\Delta_i<-\tau_c\},\\
\mathcal{H}_{\mathrm{neut}}&=\{i\in\mathcal{H}:-\tau_c\leq\Delta_i\leq\tau_n\},\\
\mathcal{H}_{\mathrm{det}}&=\{i\in\mathcal{H}:\Delta_i>\tau_n\}.
\end{aligned}
\label{eq:partition}
\end{equation}
The terms \emph{critical}, \emph{neutral}, and \emph{detrimental} refer to these score intervals at $\theta_0$. In particular, a small positive score can fall in the neutral tier. Let $\mathcal{H}_{\mathrm{drop}}\subseteq\mathcal{H}$ denote the heads eligible for masking during training.
We assign each head a masking probability as follows:
\begin{equation}
 p_i=\begin{cases}
 p_{\min},&i\in\mathcal{H}_{\mathrm{crit}}\cap\mathcal{H}_{\mathrm{drop}},\\
 p_{\mathrm{mid}},&i\in\mathcal{H}_{\mathrm{neut}}\cap\mathcal{H}_{\mathrm{drop}},\\
 p_{\max},&i\in\mathcal{H}_{\mathrm{det}}\cap\mathcal{H}_{\mathrm{drop}},\\
 0,&i\notin\mathcal{H}_{\mathrm{drop}},
 \end{cases}
\label{eq:dropout_prob}
\end{equation}
where $0<p_{\min}<p_{\mathrm{mid}}<p_{\max}<1$.
Thus, a critical head remains active more often than a neutral or detrimental head. The expected number of masked heads per batch is $\sum_{i\in\mathcal{H}}p_i$.

\subsubsection{Stochastic Head Masking and Fine-Tuning}
Following structured dropout~\cite{gomez2019learning,zhou2020scheduled}, we mask whole heads. The profile determines the masking probabilities, which remain fixed while the sampled masks vary across batches.
We independently sample a Bernoulli variable for each head and share its value across all examples in a batch,
\begin{equation}
 m_i\sim\mathrm{Bernoulli}(1-p_i),\qquad
 \widetilde{\mathbf{A}}_i=\frac{m_i}{\max(1-p_i,\epsilon)}\mathbf{A}_i,
\label{eq:dropout_mask}
\end{equation}
where $\epsilon=10^{-6}$.
For $1-p_i>\epsilon$, inverted scaling preserves the conditional expectation of the masked activation, i.e., $\mathbb{E}_{m_i}[\widetilde{\mathbf{A}}_i\mid\mathbf{A}_i]=\mathbf{A}_i$.
The scalar mask is broadcast to the corresponding output tensor (or the specified branch outputs) of the head.
The native module output becomes
\begin{equation}
\widetilde{\mathbf{O}}^{(t,l)}=\Phi_{t,l}\left(
\{\widetilde{\mathbf{A}}_{(t,l,h)}\}_{h\in[H_t]};\mathbf{R}^{(t,l)}\right).
\label{eq:masked_output}
\end{equation}
During fine-tuning on $\mathcal{D}_{\mathrm{train}}$,
we freeze the Swin-B visual backbone and the BERT
text encoder of GroundingDINO, while allowing
the remaining model parameters to be updated.
The training objective is the original detection loss:
\begin{equation}
\mathcal{L}=\mathcal{L}_{\mathrm{cls}}+\lambda_{\mathrm{box}}\mathcal{L}_{\mathrm{bbox}}
+\lambda_{\mathrm{giou}}\mathcal{L}_{\mathrm{giou}},
\label{eq:loss}
\end{equation}
where $\mathcal{L}_{\mathrm{cls}}$, $\mathcal{L}_{\mathrm{bbox}}$, and $\mathcal{L}_{\mathrm{giou}}$ denote the focal classification, $\ell_1$ bounding-box regression, and generalized IoU losses, respectively.

After training, the PGSR masks are disabled to obtain the adapted checkpoint $\theta_{\mathrm{pgsr}}$.
The initial profile $\mathcal{P}$ is not updated during fine-tuning.

\subsection{PGDM}\label{sec:pbzeroout}

PGDM uses the initial importance profile $\mathcal{P}$ to apply a fixed head mask to the detector adapted through PGSR.
Let $\mathcal{H}_{\mathrm{elig}}\subseteq\mathcal{H}$ denote the heads eligible for suppression during inference.
Using the same threshold for identifying detrimental heads $\tau_n$ as in Eq.~\eqref{eq:partition}, we define the masking set as
\begin{equation}
\begin{aligned}
\mathcal{H}_{\mathrm{mask}}&=\{i\in\mathcal{H}_{\mathrm{elig}}:\Delta_i>\tau_n\}\\
&=\mathcal{H}_{\mathrm{det}}\cap\mathcal{H}_{\mathrm{elig}}.
\end{aligned}
\label{eq:prune_set}
\end{equation}
The threshold determines the number of suppressed heads $N_{\mathrm{mask}}=|\mathcal{H}_{\mathrm{mask}}|$. It need not be the same across shot settings.
For each inference pass, the selected head outputs are set to zero:
\begin{equation}
\widetilde{\mathbf{A}}_i=\begin{cases}
\mathbf{0},&i\in\mathcal{H}_{\mathrm{mask}},\\
\mathbf{A}_i,&\text{otherwise}.
\end{cases}
\label{eq:zeroout_inference}
\end{equation}
Let $\mathbf{z}^{\mathrm{mask}}$ denote the binary gate vector with $z_i^{\mathrm{mask}}=0$ for $i\in\mathcal{H}_{\mathrm{mask}}$ and $z_i^{\mathrm{mask}}=1$ otherwise.
The final prediction is expressed as
\begin{equation}
\hat{\mathbf{y}}=\mathcal{M}(\mathbf{x};\theta_{\mathrm{pgsr}},\mathbf{z}^{\mathrm{mask}}).
\label{eq:combo}
\end{equation}
The mask and parameters remain fixed at inference. PGDM uses no inverted scaling and requires no labels for an incoming image. It zeros head outputs without removing the corresponding projections, so masking alone does not imply a reduction in computation.

\begin{algorithm}[t]
\caption{PHIDet: Unified Head Profiling and Intervention}
\label{alg:full}
\begin{algorithmic}[1]
\small
\Require Reference checkpoint $\theta_0$ after 15 epochs, support set $\mathcal{D}_{\mathrm{train}}$, validation set $\mathcal{D}_{\mathrm{val}}$, head set $\mathcal{H}$, eligible sets $\mathcal{H}_{\mathrm{drop}}$ and $\mathcal{H}_{\mathrm{elig}}$, thresholds $\tau_c,\tau_n$, and rates $p_{\min},p_{\mathrm{mid}},p_{\max}$
\State \textbf{Stage 1: IHP}
\State $b\gets F_{\theta_0}(\mathbf{1})$
\For{each $i\in\mathcal{H}$}
  \State $\Delta_i\gets F_{\theta_0}(\mathbf{1}-\mathbf{e}_i)-b$
  \State Restore the selected head
\EndFor
\State Construct $\mathcal{P}$ and global order $\pi$
\State \textbf{Stage 2: PGSR Fine-Tuning}
\State Partition $\mathcal{H}$ via Eq.~\eqref{eq:partition}
\State Assign $\{p_i\}$ via Eq.~\eqref{eq:dropout_prob}
\State Initialize from $\theta_0$ and freeze Swin-B and BERT
\State Fine-tune the remaining parameters for five epochs on $\mathcal{D}_{\mathrm{train}}$ with Eq.~\eqref{eq:loss} and batch masks from Eq.~\eqref{eq:dropout_mask}
\State Disable stochastic masking and retain $\theta_{\mathrm{pgsr}}$
\State \textbf{Stage 3: PGDM}
\State Set $\mathcal{H}_{\mathrm{mask}}\gets\mathcal{H}_{\mathrm{det}}\cap\mathcal{H}_{\mathrm{elig}}$ via Eq.~\eqref{eq:prune_set}
\State Set $z_i^{\mathrm{mask}}\gets\mathbf{1}[i\notin\mathcal{H}_{\mathrm{mask}}]$ for each $i\in\mathcal{H}$
\State \Return $\theta_{\mathrm{pgsr}},\mathbf{z}^{\mathrm{mask}}$
\end{algorithmic}
\end{algorithm}

\section{Experiments}\label{sec:exp}

\subsection{Datasets and Evaluation Protocol}\label{sec:data_protocol}
\noindent\textbf{Initialization.}
The foundation detector experiments start from pretrained GroundingDINO with a Swin-B backbone~\cite{liu2024grounding,liu2021swin}. We distinguish these pretrained weights from $\theta_0$, the checkpoint obtained after 15 epochs of target adaptation.

\par\noindent\textbf{Datasets and data splits.}
DIOR~\cite{li2020object} contains 23,463 images with 192,472 annotated instances in 20 categories. In our experiments, $K$ denotes the number of support images per category. We consider $K\in\{1,5,10\}$, with 800 images
for validation and 4,693 images for testing. This image count and definition of a shot differ from the 5,000 test images and $K$ annotated instances per category in the CD-ViTO protocol~\cite{fu2024cross}. An image can contain multiple instances of a category. 
NWPU-VHR-10~\cite{cheng2014multi} contains 650 positive and 150 negative images across ten object categories. We consider 3, 5, 10, and 20 shots with 40 images
for validation and 66 images for testing. In the classical protocol, detectors first train on seven base categories and then adapt to novel categories. In the foundation detector protocol, GroundingDINO is fine-tuned directly on all ten categories with $K$ support images per category. As in the comparison by Li et al.~\cite{li2025domainrag}, both protocols report scores for the same three novel categories, namely airplane, baseball diamond, and tennis court. The training data available to the two groups differ.
For both datasets, the test set is disjoint from
the support and validation sets.

\par\noindent\textbf{Profiling and evaluation.}
Only the support images enter the detection loss.
The validation set is used to construct the head
importance profile, which guides both stochastic
masking during fine-tuning and deterministic
masking at inference.
Final detection performance is evaluated on the
held-out test set.

\par\noindent\textbf{Metrics.}
For our GroundingDINO experiments, we use COCO-style mean average precision (mAP), averaging over categories and ten IoU thresholds from $0.50$ to $0.95$ in steps of $0.05$. On DIOR, we also report $\mathrm{AP}_S$, $\mathrm{AP}_M$, and $\mathrm{AP}_L$ for small, medium, and large objects. We express differences as percentage points. Comparisons with other studies are descriptive because their support sets, evaluation procedures, and access to target labels can differ.

\subsection{Implementation Details}\label{sec:implementation}

\noindent\textbf{Training schedule.}
We train the GroundingDINO baseline and its PHIDet variant for 20 epochs each.
The conventional training configuration uses an initial
learning rate of $3\times10^{-4}$, a batch size of 8,
a weight decay of $5\times10^{-4}$, and a warm-up
period of 3 epochs.
The weights of the classification, bounding-box
regression, and generalized IoU losses are set to
$1.0$, $5.0$, and $2.0$, respectively.
For PHIDet, the checkpoint obtained after 15 epochs
of conventional fine-tuning is used as the reference
model for IHP and the initialization for PGSR.
The model is then fine-tuned for the remaining
5 epochs with a learning rate of $1\times10^{-5}$
under the PGSR configuration.
During PGSR fine-tuning, the Swin-B visual backbone
and the BERT text encoder are frozen, while the
remaining model parameters are kept trainable.
PGDM is applied to the resulting checkpoint during
inference on the test set.
The two runs have the same epoch count. PHIDet additionally evaluates the validation set 241 times before PGSR. The comparison with the baseline measures the entire adaptation procedure, including its training schedule and access to profiling labels.
All experiments are conducted on a single NVIDIA
GeForce RTX 4090 GPU.

\par\noindent\textbf{Head Intervention Configuration.}
As summarized in Table~\ref{tab:attn_scope}, the
profiling space comprises six attention types in the
feature enhancer and decoder of GroundingDINO,
with a total of 240 attention heads.
All profiled heads are eligible for both stochastic masking during training and deterministic
suppression during inference, i.e.,
$\mathcal{H}_{\mathrm{drop}}
=\mathcal{H}_{\mathrm{elig}}
=\mathcal{H}$.
We set $\tau_c=1.0$ and $\tau_n=0.3$ in mAP points. The
masking probabilities for critical, neutral, and detrimental heads are
$(p_{\min},p_{\mathrm{mid}},p_{\max})
=(0.05,0.20,0.50)$.
These settings are shared across all six attention
types.

\begin{table}[t]
\centering
\caption{Heads profiled in the GroundingDINO feature enhancer and decoder. Each fusion head counts once across the two branches.}
\label{tab:attn_scope}
\small
\setlength{\tabcolsep}{2pt}
\renewcommand{\arraystretch}{1.1}
\begin{tabular*}{\columnwidth}{@{\extracolsep{\fill}}lccc@{}}
\hline
\textbf{Attention type}
& $L_t$ & $H_t$ & $|\mathcal{H}_t|$ \\
\hline
Encoder self-attention (E-SA)     & 6 & 8 & 48 \\
Encoder text self-attn. (E-TSA)   & 6 & 4 & 24 \\
Encoder fusion attention (E-FA)   & 6 & 4 & 24 \\
Decoder self-attention (D-SA)     & 6 & 8 & 48 \\
Decoder image cross-attn. (D-ICA) & 6 & 8 & 48 \\
Decoder text cross-attn. (D-TCA)  & 6 & 8 & 48 \\
\hline
\textbf{Total} & & & \textbf{240} \\
\hline
\end{tabular*}

\end{table}

\subsection{Comparison with Existing Methods}
\label{sec:Detection Results}

\subsubsection{Results on DIOR}

Table~\ref{tab:dior_main} reports 1-shot, 5-shot, and 10-shot results on DIOR. PHIDet reaches 23.1\%, 41.0\%, and 49.1\% mAP. Compared with 19.7\%, 37.1\%, and 44.3\% for the GroundingDINO baseline, the corresponding gains are 3.4, 3.9, and 4.8 points. The largest difference occurs with ten support images per category. Among methods using the Swin-B backbone, PHIDet achieves
mAP gains of 6.7, 4.8, and 4.4 points over
ETS~\cite{pan2025enhance}, and 3.8, 4.3, and 4.1 points
over Domain-RAG~\cite{li2025domainrag}, respectively.

\begin{table}[t]
\begin{threeparttable}
\caption{DIOR mAP (\%). The shot count for PHIDet specifies support images per category.}
\label{tab:dior_main}
\centering
\small
\setlength{\tabcolsep}{2pt}
\renewcommand{\arraystretch}{1.1}
\begin{tabular*}{\columnwidth}{@{\extracolsep{\fill}}llccc@{}}
\hline
\textbf{Method} & \textbf{Backbone} & \textbf{1-shot} & \textbf{5-shot} & \textbf{10-shot} \\
\hline
Meta-RCNN~\cite{yan2019meta}               & ResNet-50    & 7.8  & 17.7 & 20.6 \\
TFA w/cos~\cite{wang2020frustratingly}              & ResNet-50    & 8.0  & 18.1 & 20.5 \\
FSCE~\cite{sun2021fsce}                   & ResNet-50    & 8.6  & 18.7 & 21.9 \\
DeFRCN~\cite{qiao2021defrcn}               & ResNet-50    & 9.3  & 18.9 & 22.9 \\
Distill-cdfsod~\cite{xiong2023cdfsod}      & ResNet-50    & 10.5 & 19.1 & 26.5 \\
ViTDet-FT~\cite{li2022vitdet}             & ViT-B/14    & 12.9 & 23.3 & 29.4 \\
Detic~\cite{zhou2022detecting}                 & ViT-L/14    & 0.1  & 0.1  & 0.1  \\
Detic-FT~\cite{zhou2022detecting}              & ViT-L/14    & 4.1  & 12.1 & 15.4 \\
DE-ViT~\cite{zhang2023detect}               & ViT-L/14    & 2.7  & 7.8  & 8.4  \\
CD-ViTO~\cite{fu2024cross}                 & ViT-L/14    & 17.8 & 26.9 & 30.8 \\
GroundingDINO~\cite{liu2024grounding}  & Swin-B   & 19.7 & 37.1 & 44.3 \\
ETS~\cite{pan2025enhance}                & Swin-B      & 16.4 & 36.2 & 44.7 \\
Domain-RAG~\cite{li2025domainrag}      & Swin-B      & 19.3 & 36.7 & 45.0 \\
PHIDet (Ours)            & Swin-B   & \textbf{23.1} & \textbf{41.0} & \textbf{49.1} \\
\hline
\end{tabular*}
\end{threeparttable}
\end{table}

Table~\ref{tab:scale_ap} breaks down DIOR performance by object size. PHIDet improves over GroundingDINO in all nine combinations of shot count and scale. With one shot, the largest gain is on medium objects, for which AP rises from 16.5\% to 21.0\%. With ten shots, the gains are 3.5, 1.6, and 5.8 points for small, medium, and large objects, respectively. Thus, the benefit extends across scales, although the scale with the largest gain varies with the support set.

\begin{table}[t]
\begin{threeparttable}
\caption{DIOR AP (\%) for small (S), medium (M), and large (L) objects under the evaluation protocol in Sec.~\ref{sec:data_protocol}.}
\label{tab:scale_ap}
\centering
\small
\renewcommand{\arraystretch}{1.1}
\setlength{\tabcolsep}{1.5pt}
\begin{tabular*}{\columnwidth}{@{\extracolsep{\fill}}l ccc ccc ccc@{}}
\hline
& \multicolumn{3}{c}{\textbf{1-shot}}
& \multicolumn{3}{c}{\textbf{5-shot}}
& \multicolumn{3}{c}{\textbf{10-shot}} \\
\textbf{Method}
& AP\textsubscript{S} & AP\textsubscript{M} & AP\textsubscript{L}
& AP\textsubscript{S} & AP\textsubscript{M} & AP\textsubscript{L}
& AP\textsubscript{S} & AP\textsubscript{M} & AP\textsubscript{L} \\
\hline
GroundingDINO~\cite{liu2024grounding}
& 8.3    & 16.5   & 28.4
& 12.6   & 28.7   & 50.3
& 15.1    & 34.2   & 57.2 \\
ETS~\cite{pan2025enhance}
& 5.5   & 14.5  & 20.3
& 12.1   & 24.5   & 45.7
& 14.0   & 33.8   & 58.9   \\
Domain-RAG~\cite{li2025domainrag}
& 7.3   & 16.4   & 25.8
& 12.3   & 27.1   & 47.4
 & 16.2  & 35.0   & 60.6   \\
PHIDet (Ours)
& \textbf{9.1} & \textbf{21.0} & \textbf{30.6}
& \textbf{13.9} & \textbf{29.6} & \textbf{53.5}
& \textbf{18.6} & \textbf{35.8} & \textbf{63.0} \\
\hline
\end{tabular*}
\end{threeparttable}
\end{table}

\begin{figure*}[t] 
    \centering
    \includegraphics[width=\linewidth]{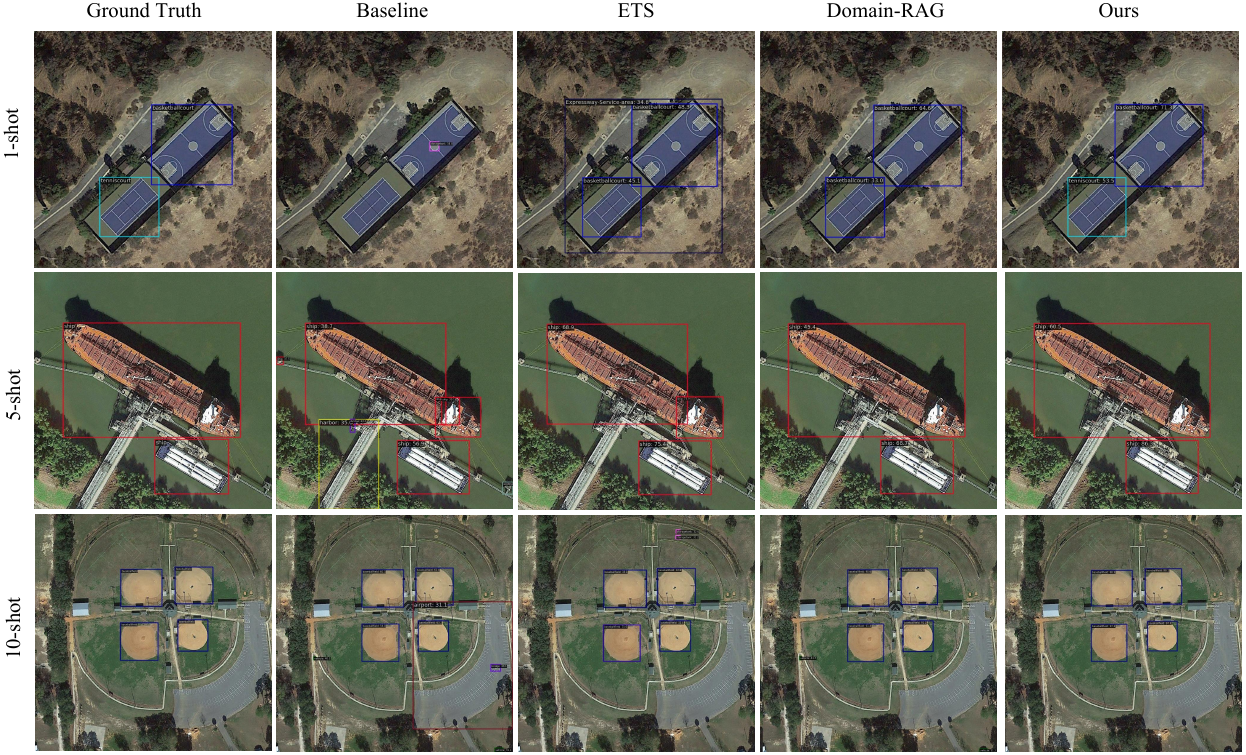}
    \caption{Visualization of detection results on the DIOR dataset under 1-shot, 5-shot and 10-shot settings.}
    \label{fig:DIOR}
\end{figure*}

Fig.~\ref{fig:DIOR} compares predictions on scenes with adjacent sports facilities, ships in a harbor, and groups of baseball fields. In the harbor example, PHIDet retains detections on ships while producing fewer boxes on the surrounding background. The sports scenes illustrate a related challenge, distinguishing nearby objects with similar outlines. These examples illustrate individual predictions, while Table~\ref{tab:scale_ap} quantifies performance across the dataset.

\begin{figure}[t]
    \centering
    \includegraphics[width=\linewidth]{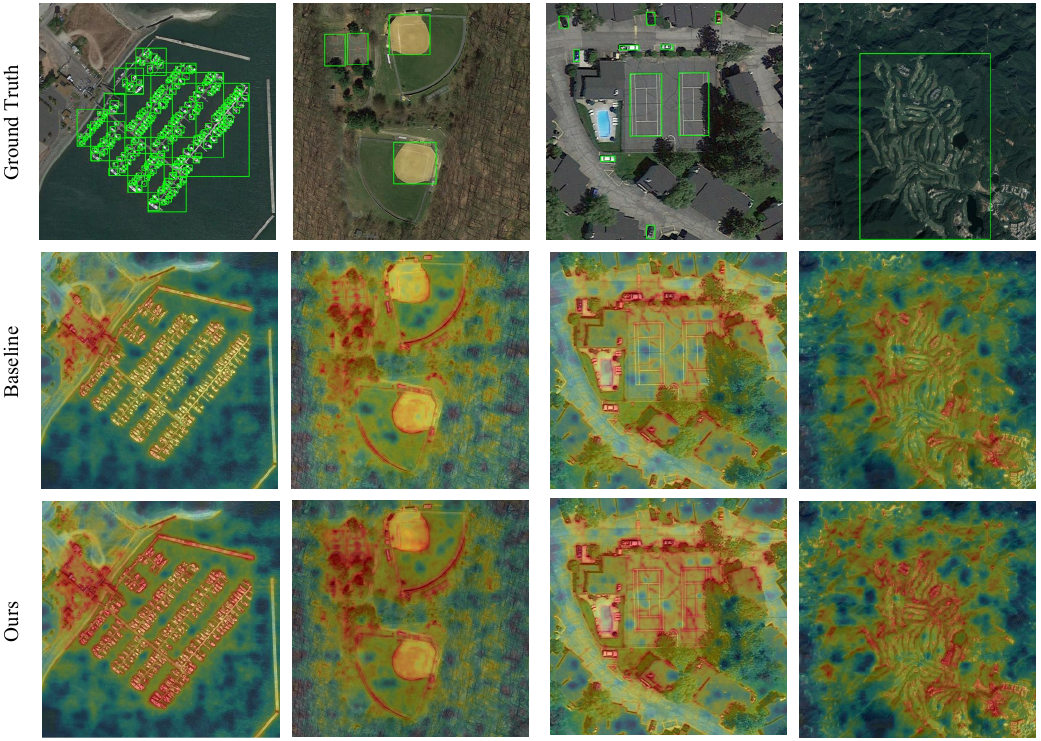}
    \caption{Comparison of feature activation maps
    on DIOR. The first row shows the input images
    with ground-truth annotations, followed by the
    activation maps of GroundingDINO and PHIDet.
    Warmer colors indicate higher displayed
    activation intensity.}
    \label{fig:heatmap}
\end{figure}

Fig.~\ref{fig:heatmap} compares feature activations on the same DIOR images. In several examples, the strongest PHIDet responses coincide more closely with the annotated objects, while GroundingDINO also responds to nearby background. The maps illustrate spatial differences between the two detectors. Attributing a gain to a particular head requires the intervention in Eq.~\eqref{eq:delta_map}.

\subsubsection{Results on NWPU-VHR-10}\label{sec:nwpu}
Table~\ref{tab:nwpu_main} presents the results on
NWPU-VHR-10 under two different training protocols.
The upper block reports classical few-shot detection
methods trained on seven base categories, while the
lower block reports foundation detector methods
directly adapted to all ten categories.
PHIDet achieves 69.4\%, 73.1\%, 73.7\%, and 77.8\%
mAP at 3, 5, 10, and 20 shots, respectively,
outperforming the GroundingDINO baseline by
8.1, 4.3, 3.5, and 4.0 mAP points.
PHIDet also achieves the highest mAP among the
compared foundation detector methods across all
four shot settings.
Notably, the largest improvement of 8.1 mAP points
is observed in the 3-shot setting.

\begin{table}[t]
\begin{threeparttable}
\caption{NWPU-VHR-10 mAP (\%) on airplane, baseball diamond, and tennis court. The upper block uses base class training. The lower block adapts the detector on all ten classes. Bold identifies the highest score in the lower block only.}
\label{tab:nwpu_main}
\centering
\small
\renewcommand{\arraystretch}{1.1}
\setlength{\tabcolsep}{2pt}
\begin{tabular*}{\columnwidth}{@{\extracolsep{\fill}}l l c c c c@{}}
\hline
\textbf{Method} &
\textbf{Backbone} & \textbf{3-shot}  &\textbf{5-shot} & \textbf{10-shot} & \textbf{20-shot} \\
\hline
Meta-RCNN~\cite{yan2019meta}            & ResNet-50 & 20.5 & 21.8 & 27.0 & 28.2   \\
FsDetView~\cite{xiao2022fewshot}         & ResNet-50 & 24.6 & 29.6 & 31.8 & 32.7 \\
TFA w/cos~\cite{wang2020frustratingly}            & ResNet-50 & 16.2 & 20.5 & 21.2 & 21.6  \\
P-CNN~\cite{cheng2021prototype}         & ResNet-50 & 41.8 & 49.2 & 63.3 & 66.8 \\
FSOD~\cite{fan2020few}              & ResNet-50 & 11.0 & 15.1 & 16.2 & 17.1  \\
FSCE~\cite{sun2021fsce}                 & ResNet-50 & 41.6 & 48.8 & 60.0 & 79.6  \\
ICPE~\cite{lu2023breaking}              & ResNet-50 & 6.1  & 9.1  & 12.0 & 12.2   \\
VFA~\cite{han2023few}               & ResNet-50 & 13.1 & 15.1 & 13.9 & 20.2  \\
SAE-FSDet~\cite{liu2024sae}         & ResNet-50 & 58.0 & 59.4 & 71.0 & 85.1  \\
\hline
ETS~\cite{pan2025enhance}    & Swin-B & 59.2 & 64.6 & 67.7 & 70.6  \\
Domain-RAG~\cite{li2025domainrag}   & Swin-B & 58.2 & 62.1 & 66.6 & 69.7  \\ 
GroundingDINO~\cite{liu2024grounding}  & Swin-B   & 61.3 & 68.8 & 70.2 & 73.8 \\
PHIDet (Ours)        & Swin-B   & \textbf{69.4} & \textbf{73.1} & \textbf{73.7} & \textbf{77.8} \\
\hline
\end{tabular*}
\end{threeparttable}
\end{table}

\begin{figure*}[t] 
    \centering
    \includegraphics[width=\linewidth]{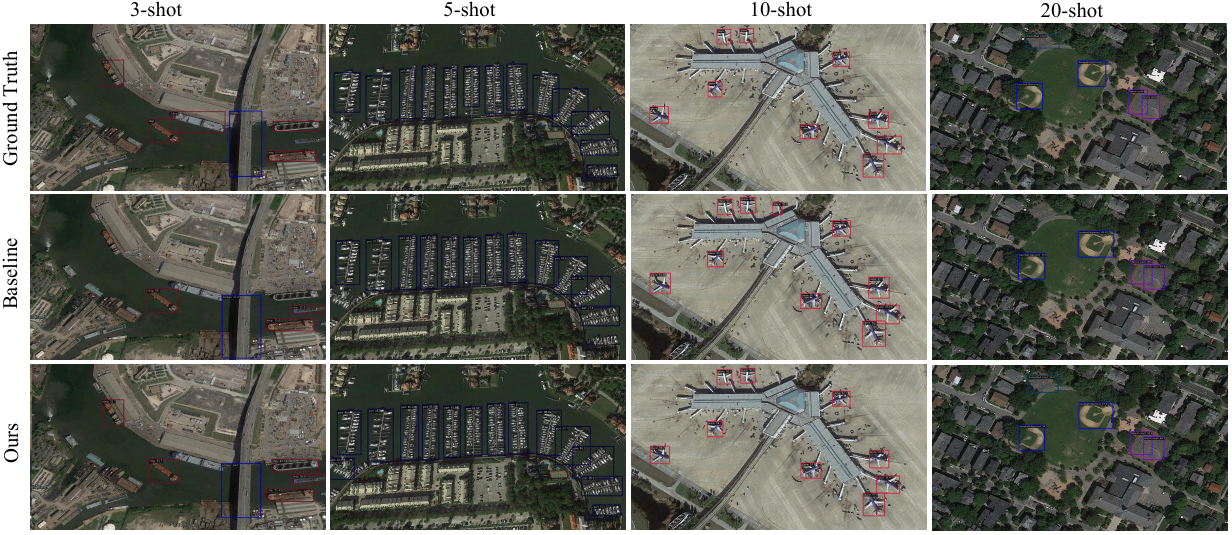}
    \caption{GroundingDINO and PHIDet predictions on NWPU-VHR-10 at four shot counts. The visualizations include categories beyond the three used to compute novel class mAP.}
    \label{fig:NWPU}
\end{figure*}

Fig.~\ref{fig:NWPU} shows predictions in harbor, parking, airport, and sports scenes. The airport example illustrates the challenge of separating adjacent aircraft. The figure also shows detections outside the three novel categories, such as ships and vehicles. These provide visual context only and do not enter the novel class mAP in Table~\ref{tab:nwpu_main}.

\subsection{Head Importance Profiling Stability}
Reusing $\mathcal{P}$ for PGDM raises two questions. Does fine-tuning preserve the overall ordering of heads, and do the same heads still exceed the suppression threshold? For this analysis only, we repeat IHP after PGSR to obtain $\mathcal{P}'$. We use Spearman correlation to compare the rankings of all 240 heads. Let $\mathcal{H}_{\mathrm{det}}^{(0)}$ and $\mathcal{H}_{\mathrm{det}}^{(1)}$ be the sets exceeding $\tau_n$ before and after PGSR, respectively. We measure retention as
\begin{equation}
\text{Retention} = \frac{\left|\mathcal{H}_{\text{det}}^{(0)} \cap \mathcal{H}_{\text{det}}^{(1)}\right|}{\left|\mathcal{H}_{\text{det}}^{(0)}\right|},
\end{equation}
which quantifies the fraction of initially identified detrimental heads that remain detrimental after fine-tuning. 

\begin{table}[t]
\centering
\caption{Agreement between DIOR profiles before and after PGSR. Retention is the fraction of initially detrimental heads that still exceed the same threshold.}
\label{tab:ranking_stability}
\small
\setlength{\tabcolsep}{4pt}
\renewcommand{\arraystretch}{1.15}
\begin{tabular*}{\columnwidth}{@{\extracolsep{\fill}}lccc@{}}
\hline
\textbf{Metric} & \textbf{1-shot} & \textbf{5-shot} & \textbf{10-shot} \\
\hline
Spearman correlation       & 0.914 & 0.887 & 0.861 \\
Detrimental head retention & 0.600 & 0.875 & 0.500 \\
\hline
\end{tabular*}
\end{table}

\begin{figure*}[t] 
    \centering
    \includegraphics[width=\linewidth]{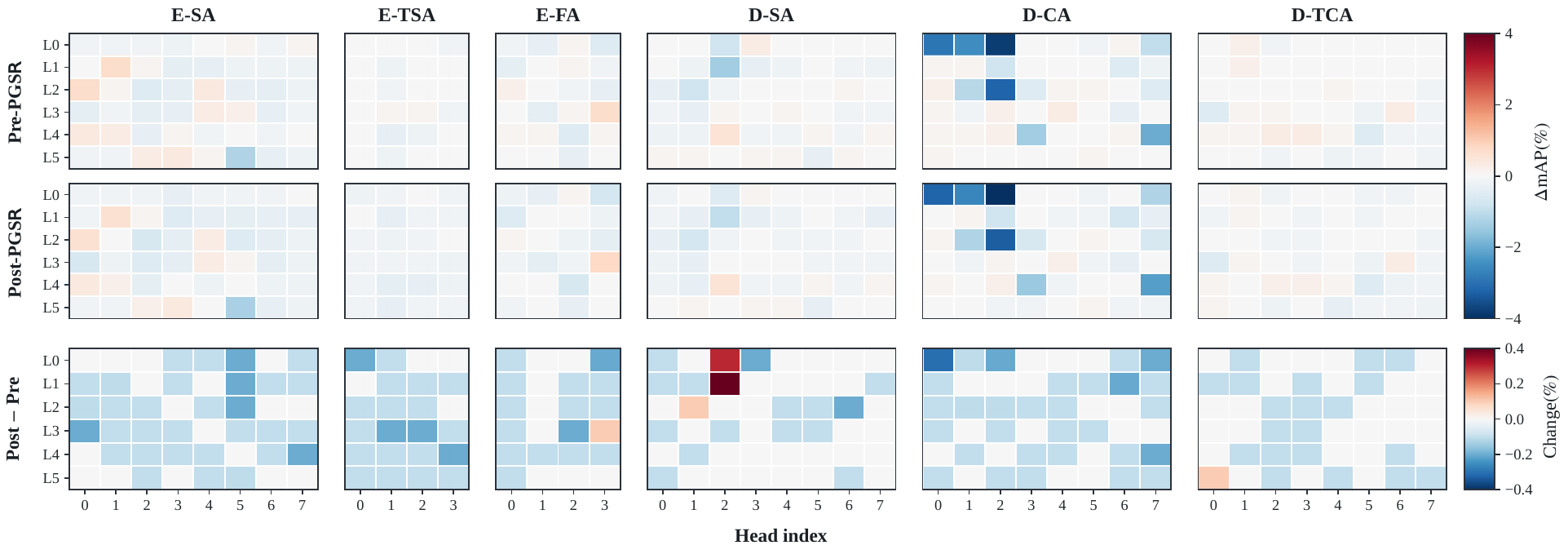}
    \caption{Head scores on DIOR with one shot. The panels show scores before PGSR, scores after PGSR, and their difference in mAP points. Rows index layers within each attention type. D-CA denotes decoder image cross-attention (D-ICA in Table~\ref{tab:attn_scope}).}
    \label{fig:pre_post_1shot}
\end{figure*}

Table~\ref{tab:ranking_stability} shows that the two measures capture different aspects of stability. Spearman correlations range from 0.861 to 0.914, yet only 60.0\%, 87.5\%, and 50.0\% of the initially detrimental heads remain above the threshold at 1, 5, and 10 shots. A small change near the threshold can alter membership without substantially changing the overall ranking. Fig.~\ref{fig:pre_post_1shot} shows the corresponding changes for individual heads in the 1-shot setting. We therefore assess the practical value of reusing the initial mask by measuring its effect on mAP after PGSR.

\subsection{Ablation Study}\label{sec:ablation}
\subsubsection{Component-Wise Ablation}
Table~\ref{tab:abl_combined} compares training and inference interventions on DIOR. Relative to GroundingDINO, IHP with PGSR improves mAP by 2.6, 3.0, and 3.5 points at 1, 5, and 10 shots, while IHP with PGDM alone improves it by 1.7, 2.1, and 1.9 points. Applying PGDM to the PGSR checkpoint raises mAP from 22.3\%, 40.1\%, and 47.8\% to 23.1\%, 41.0\%, and 49.1\%. These additional gains of 0.8, 0.9, and 1.3 points show that the initial mask remains useful in all three settings, even when only half of the selected heads remain above the threshold at ten shots. The gains from the two interventions overlap, so their individual effects cannot simply be added.

\subsubsection{Comparison of Head Masking Strategies}

To investigate the contribution of the importance profile
to stochastic head regularization, we compare PGSR with
Uniform Dropout and Random Assignment on DIOR under
the 1-shot, 5-shot, and 10-shot settings.
For a controlled comparison, all three masking strategies
share the same expected number of masked attention heads
per mini-batch within each few-shot setting.
The expected masking budget for the $K$-shot setting
is defined as
\begin{equation}
\begin{aligned}
B_K ={}&
|\mathcal{H}_{\mathrm{crit}}^{(K)}|p_{\min}\\
&+|\mathcal{H}_{\mathrm{neut}}^{(K)}|p_{\mathrm{mid}}\\
&+|\mathcal{H}_{\mathrm{det}}^{(K)}|p_{\max},
\end{aligned}
\label{eq:masking_budget}
\end{equation}
where $K\in\{1,5,10\}$ and the three head sets are
obtained from the corresponding importance profile.

Uniform Dropout assigns an identical masking probability
$p_{\mathrm{uni}}^{(K)}=B_K/|\mathcal{H}|$ to all
attention heads, without considering their individual
contributions.
Random Assignment randomly partitions attention heads
into three categories while preserving the number of
heads in each category and the corresponding masking
probabilities of PGSR.
The random category assignment remains fixed throughout
fine-tuning.
In contrast, PGSR assigns masking probabilities according
to the signed importance scores obtained by IHP.
All other training configurations remain identical,
and PGDM is disabled during inference to isolate
the effect of stochastic head regularization.

\begin{table}[t]
\caption{DIOR mAP (\%) with stochastic masking during training (PGSR), fixed masking at inference (PGDM), or both. IHP supplies the scores for either intervention.}
\label{tab:abl_combined}
\centering
\small
\renewcommand{\arraystretch}{1.15}
\setlength{\tabcolsep}{1.7pt}
\begin{tabular*}{\columnwidth}{@{\extracolsep{\fill}}ccccccc@{}}
\hline
\textbf{Method} & \textbf{IHP} & \textbf{PGSR} & \textbf{PGDM} &
\textbf{1-shot} & \textbf{5-shot} & \textbf{10-shot} \\
\hline
GroundingDINO &   \xmark        & \xmark        & \xmark        & 19.7 & 37.1 & 44.3 \\
\hline
& $\checkmark$  & $\checkmark$  & \xmark        & 22.3 & 40.1 & 47.8 \\
PHIDet & $\checkmark$  & \xmark        & $\checkmark$  & 21.4 & 39.2 & 46.2 \\
& $\checkmark$  & $\checkmark$  & $\checkmark$  & \textbf{23.1} & \textbf{41.0} & \textbf{49.1} \\
\hline
\end{tabular*}
\end{table}

\begin{table}[t]
\centering
\caption{Masking strategies on DIOR without PGDM. $B$ is the expected number of masked heads per batch, shown to one decimal place. mAP is reported in percent.}
\label{tab:masking_strategy}
\small
\renewcommand{\arraystretch}{1.15}
\setlength{\tabcolsep}{3pt}
\begin{tabular*}{\columnwidth}{@{\extracolsep{\fill}}l cc cc cc@{}}
\hline
\multirow{2}{*}{\textbf{Method}}
& \multicolumn{2}{c}{\textbf{1-shot}}
& \multicolumn{2}{c}{\textbf{5-shot}}
& \multicolumn{2}{c}{\textbf{10-shot}} \\
\cline{2-7}
& $B$ & mAP
& $B$ & mAP
& $B$ & mAP \\
\hline
GroundingDINO
& 0 & 19.7
& 0 & 37.1
& 0 & 44.3 \\

Uniform Dropout
& 47.8 & 19.9
& 47.2 & 37.5
& 46.1 & 44.0 \\

Random Assignment
& 47.8 & 19.6
& 47.2 & 37.2
& 46.1 & 44.5 \\

PGSR (Ours)
& 47.8 & 22.3
& 47.2 & 40.1
& 46.1 & 47.8 \\
\hline
\end{tabular*}
\end{table}

Table~\ref{tab:masking_strategy} separates the effect of assigning rates to specific heads from that of masking more heads. Relative to GroundingDINO, uniform masking changes mAP by $+0.2$, $+0.4$, and $-0.3$ points at 1, 5, and 10 shots. Random assignment changes it by $-0.1$, $+0.1$, and $+0.2$ points, respectively. Neither control yields a gain at every shot count.


At the same expected budgets, PGSR exceeds Uniform Dropout by 2.4, 2.6, and 3.8 points and Random Assignment by 2.7, 2.9, and 3.3 points. The comparison with Random Assignment is especially informative because it preserves the number of heads assigned to each rate. The observed advantage therefore depends on which heads receive each probability, beyond the choice of the three probabilities themselves.

\subsubsection{Effect of the Number of Suppressed Heads}
\begin{figure}[t]
\centering
\includegraphics[width=\linewidth]{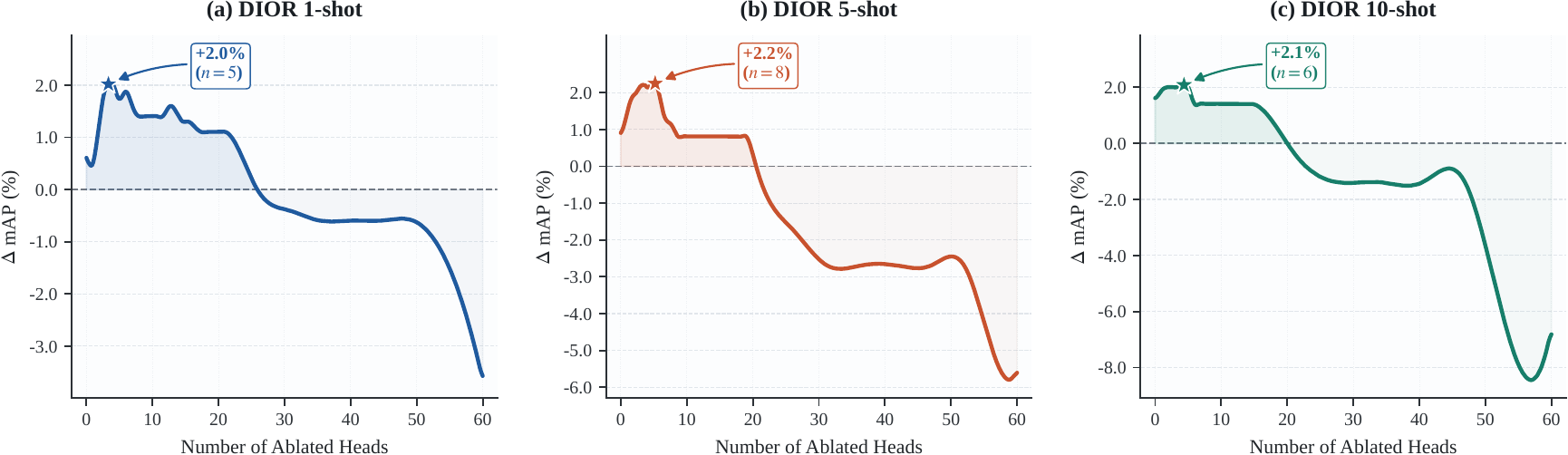}
\caption{Effect of progressive head suppression on DIOR
under the 1-, 5-, and 10-shot settings. Attention heads
are cumulatively masked in descending order of their
IHP importance scores. The vertical axis denotes the
mAP change relative to the unmasked detector, and the
marked points indicate the maximum performance gains.}
\label{fig:ablatedheads}
\end{figure}

Fig.~\ref{fig:ablatedheads} examines joint masking by progressively suppressing heads in descending order of $\Delta_i$. The largest observed improvements over the unmasked detector are 2.0, 2.2, and 2.1 mAP points when 5, 8, and 6 heads are masked at 1, 5, and 10 shots, respectively. With further suppression, mAP eventually falls below the unmasked baseline. In particular, 63 individual masks improve the DIOR 1-shot score in Fig.~\ref{fig:head_heterogeneity}, yet the cumulative curve peaks after only five heads. Individual gains therefore do not predict the best joint mask by simple addition. The peaks describe a sweep over mask sizes. PGDM selects heads by $\tau_n$ and does not use the peak of each curve as its operating point.

\subsubsection{Sensitivity to Partition Thresholds}

Table~\ref{tab:abl_hp2_tau} varies the cutoffs that define the three tiers. At $\tau_c=1.0$, raising $\tau_n$ from 0.2 to 0.3 increases mean mAP from 37.1\% to 37.7\%. Raising it to 0.5 reduces the mean to 37.3\%. The difference is largest at five shots, where the corresponding scores are 39.8\%, 41.0\%, and 39.8\%. At ten shots, both 0.3 and 0.5 yield 49.1\%.
At $\tau_n=0.2$, raising $\tau_c$ from 0.5 to 1.0 improves the mean by 0.3 points but lowers the 5-shot score by 0.6 points. The default pair $(1.0,0.3)$ has the highest mean among the five pairs tested. Since $\tau_n$ affects both PGSR and PGDM, this sweep cannot attribute the change to either stage alone.

\begin{table}[t]
\caption{DIOR mAP (\%) for five threshold pairs. Avg. is the arithmetic mean across the three shot settings.}
\label{tab:abl_hp2_tau}
\centering
\renewcommand{\arraystretch}{1.15}
\setlength{\tabcolsep}{3pt}
\begin{tabular*}{0.85\columnwidth}{@{\extracolsep{\fill}}lccccc@{}}
\hline
\multicolumn{2}{c}{\textbf{Hyperparameters}} & \multicolumn{4}{c}{\textbf{shot settings}} \\
\hline
\textbf{$\tau_c$} & \textbf{$\tau_n$} & 1-shot & 5-shot & 10-shot & Avg.\\
\hline
0.5 & 0.2 & 22.6 & 40.4 & 47.5 & 36.8\\
1.0 & 0.2 & 22.9 & 39.8 & 48.6 &  37.1\\
1.0 & 0.3 & \textbf{23.1} & \textbf{41.0} & \textbf{49.1} & \textbf{37.7}\\
1.0 & 0.5 & 23.0 & 39.8 & \textbf{49.1} & 37.3\\
2.0 & 0.7 & 21.4 & 38.3 & 45.3 &  35.0\\
\hline
\end{tabular*}
\end{table}

\subsubsection{Sensitivity to Masking Probabilities $p$}
Table~\ref{tab:abl_hp2} compares the three masking rates in Eq.~\eqref{eq:dropout_prob}. With $p_{\min}=0.05$ and $p_{\mathrm{mid}}=0.15$, raising $p_{\max}$ from 0.30 to 0.50 increases mean mAP from 36.3\% to 37.1\%. With $p_{\max}=0.50$ and $p_{\min}=0.05$, raising $p_{\mathrm{mid}}$ from 0.15 to 0.20 further increases the mean to 37.7\%. The largest gain in this comparison occurs at five shots, where mAP rises from 39.7\% to 41.0\%.

Starting from the default rates $(0.05,0.20,0.50)$, increasing only $p_{\min}$ to 0.10 reduces the mean to 35.7\%, while increasing only $p_{\max}$ to 0.70 reduces it to 35.5\%. These comparisons favor the default rates among those tested. Changing a rate also changes the expected number of masked heads, so the matched budgets in Table~\ref{tab:masking_strategy} provide a more direct test of the assignment rule.

\begin{table}[t]
\caption{DIOR mAP (\%) for different masking probabilities. Avg. is the arithmetic mean across the three shot settings.}
\label{tab:abl_hp2}
\centering
\renewcommand{\arraystretch}{1.15}
\setlength{\tabcolsep}{3pt}
\begin{tabular*}{0.85\columnwidth}{@{\extracolsep{\fill}}ccccccc@{}}
\hline
\multicolumn{3}{c}{\textbf{Hyperparameters}} & \multicolumn{4}{c}{\textbf{shot settings}} \\
\hline
\textbf{$p_{\min}$} & \textbf{$p_{\mathrm{mid}}$} & \textbf{$p_{\max}$} &
1-shot & 5-shot & 10-shot & Avg.\\
\hline
0.05 & 0.15 & 0.30   & 21.4        & 38.9    & 48.6   &  36.3\\
0.05 & 0.15 & 0.50   & 22.8        & 39.7    & 48.8 & 37.1\\
0.05 & 0.20 & 0.50   & \textbf{23.1} & \textbf{41.0}    & \textbf{49.1}  & \textbf{37.7}\\
0.10 & 0.20 & 0.50   & 21.7        & 39.2               & 46.3 & 35.7\\
0.05 & 0.20 & 0.70   & 21.4         & 38.5              & 46.7 & 35.5\\
\hline
\end{tabular*}
\end{table}

\section{Conclusion}

PHIDet uses the change in detection accuracy after masking an attention head to guide how often that head participates in fine-tuning and whether it remains active at inference. On DIOR, assigning masking rates according to these changes outperforms random assignment at the same expected budget. Reusing the initial profile at inference adds 0.8 to 1.3 mAP points after stochastic regularization, even though the set of heads above the threshold changes during adaptation. Across the evaluated settings, PHIDet improves over GroundingDINO by 3.4 to 4.8 points on DIOR and 3.5 to 8.1 points on NWPU-VHR-10. These results demonstrate the effectiveness of head profiling in guiding both
few-shot adaptation and inference.

\bibliographystyle{IEEEtran}
\bibliography{ref}
\end{document}